\documentclass{article}

\usepackage{arxiv}

\usepackage[utf8]{inputenc} 
\usepackage[T1]{fontenc}    

\usepackage{amsmath}   
\usepackage{hyperref}       
\usepackage{url}            
\usepackage{booktabs}       
\usepackage{amsfonts}       
\usepackage{nicefrac}       
\usepackage{microtype}      
\usepackage{cleveref}       
\usepackage{lipsum}         
\usepackage{graphicx}
\usepackage{natbib}
\usepackage{doi}

\usepackage{multirow}
\usepackage[table]{xcolor}

\definecolor{loopdaslavender}{HTML}{EEE8FA}
\newcommand{\loopdascell}[1]{\cellcolor{loopdaslavender}#1}

\title{LoopDAS: Delta-Guided Activation Sparsity for Efficient Inference in Looped Language Models}

\author{%
  \textbf{Zhaoxu Ding}\textsuperscript{1,\dag}\quad
  \textbf{Yuan Hua}\textsuperscript{1,2,\dag}\quad
  \textbf{Zhijie Jian}\textsuperscript{1}\quad
  \textbf{Ziyi Cheng}\textsuperscript{1}\quad
  \textbf{Jilin Zhang}\textsuperscript{1}\quad
  \textbf{Hong Chen}\textsuperscript{1,*}\\[0.5em]
  \normalfont\textsuperscript{1}School of Integrated Circuits, Tsinghua University, Beijing, China\\
  \normalfont\textsuperscript{2}Peng Cheng Laboratory, Shenzhen, China\\[0.35em]
  \normalfont\small\textsuperscript{\dag}These authors contributed equally.\qquad
  \textsuperscript{*}Corresponding author: \href{mailto:hongchen@tsinghua.edu.cn}{\texttt{hongchen@tsinghua.edu.cn}}.
}

\renewcommand{\shorttitle}{LoopDAS}

\renewcommand{\undertitle}{}   
\date{} 

\begin{document}
\maketitle

\begin{abstract}
Looped language models offer a way to improve large language model performance within a limited parameter budget. By repeatedly applying a shared Transformer block, they increase effective computational depth, which allows smaller models to match the performance of larger non-looped models. As recurrent depth increases, each recurrent step requires another pass through the same linear projections for each token, increasing decoding latency. Activation sparsity can improve inference efficiency in looped language models by selecting a subset of input channels for each projection. This reduces computation at each recurrent step. However, existing training-free methods select channels based on their importance at the current step and compute each sparse projection independently. These methods do not fully exploit the fact that adjacent recurrent steps share the same projection weights. To address this limitation, this paper proposes \textbf{LoopDAS}, a training-free, \underline{d}elta-guided \underline{a}ctivation \underline{s}parsity method for \underline{looped} language models. LoopDAS achieves cross-step reuse through two mechanisms: Delta-Guided Cross-Loop Updates (DCU) and Cross-Loop Difference Calibration and Rotation (CDCR). DCU selects channels to update based on the difference between the current projection input and the cached effective input. It computes output increments only for the selected channels, which enables efficient sparse computation. CDCR fits orthogonal rotations using cross-step activation differences from dense calibration trajectories and projection weight statistics. This allows the same number of channel updates to approximate the full projection increment more accurately. On Ouro-1.4B, Ouro-2.6B, and Huginn, LoopDAS achieves lower perplexity than existing sparse baselines on both WikiText-2 and C4 at 40\%, 50\%, and 60\% activation sparsity. At 60\% sparsity, Huginn achieves 62.77\% average accuracy across eight zero-shot tasks, close to the dense model's 62.80\% and 1.32 percentage points above the strongest sparse baseline. On an NVIDIA A100 GPU, custom kernels deliver \(1.228\times\) to \(1.457\times\) decoding speedups over dense execution on Huginn. These results demonstrate that LoopDAS offers an efficient, training-free solution for accelerating inference in looped language models through activation sparsity.
\end{abstract}

\keywords{Activation Sparsity \and Looped Language Models \and Delta-Guided Updates}

\section{Introduction}

Large language models have demonstrated strong capabilities across a
range of tasks, including language understanding, mathematical
reasoning, and code generation. Much of this progress has been driven
by continued growth in model size, which places greater demands on
high-quality training data, computing resources, and electricity.
These resource demands raise the question of how to improve model
performance within a fixed parameter budget. Looped language models
offer a solution to this problem. By repeatedly applying the same
weight-shared Transformer block within a single forward pass, they
iteratively refine hidden states in latent space and increase
effective computational depth at a fixed parameter count. This allows
smaller models to achieve strong performance comparable to that of
larger non-looped models~\citep{geiping2025huginn,zhu2025ouro}.
Although weight sharing enables better model performance within a
fixed parameter budget, additional recurrent steps require repeated
execution of the recurrent block's attention and feed-forward
projections for the same token, which increases decoding
latency~\citep{yang2026flashloop}. How to preserve the performance gains
from additional recurrent steps while reducing end-to-end latency
remains a key challenge in deploying looped language models.

Existing inference optimizations for looped language models target
the execution cost of recurrent steps, the decoding critical path,
and cross-loop caches to reduce computation, memory traffic, and
storage requirements. LoopQuant~\citep{zhao2026loopquant} quantizes both
weights and activations in the shared recurrent block and allocates
activation bit widths according to the quantization sensitivity of
individual recurrent steps. LoopSpec~\citep{cho2026loopspec} overlaps
drafting at shallow recurrent depths with verification at full depth,
which reduces serial dependencies during decoding.
ResidualQuant~\citep{kim2026residualquant} uses the KV states of the final
recurrent step as a reference and represents the KV states of earlier
steps with low-bit residuals to reduce cache memory. Dynamic sparse
training has shown that sparse weight connectivity can reduce
computation across a range of neural network
architectures~\citep{zhang2025chts,hua2026chsnn,hua2026schts}.
Each recurrent step requires less computation and incurs less memory
traffic when fewer weight connections or input channels participate in
the shared projections. As the inputs to these projections evolve
across steps, channel importance changes~\citep{huang2026loopprune}.
The choice of which connections to retain is therefore critical. A
single weight mask shared across all steps allows pruned connections
to be removed permanently, reducing both storage and computation.
Such a mask may remove connections that remain important at particular
steps and degrade model quality. Step-specific weight masks allow each
step to retain the connections it needs, but require storing the union
of weights used across steps along with additional indices. Unlike
weight sparsity, activation sparsity selects channels at inference time
based on each token's input at the current recurrent step. Channels
skipped at one step can be used again at later steps, which enables
flexible and efficient sparse computation with a single set of shared
weights.

Activation sparsity methods broadly fall into two categories,
training-based and training-free. Training-based methods adapt a model
to sparse execution by updating its parameters or training a channel
selection module~\citep{song2025prosparse,liu2023dejavu}. The
additional data and compute required for training limit their
widespread use. Training-free methods use a small calibration set to
apply activation sparsity to pretrained models. Their low adaptation
cost has attracted considerable attention.
TEAL~\citep{liu2025teal} selects input channels for attention and
feed-forward projections using current activation magnitudes.
WINA~\citep{chen2026wina} combines activation magnitudes with the norms
of the corresponding weight columns to prioritize channels with a
larger effect on the projection output. LaRoSA~\citep{liu2025larosa}
fits layerwise orthogonal rotations to calibration activations so that
fewer channels in the rotated basis can better approximate the full
projection. However, these methods were designed for conventional
large language models and approximate the full projection
independently at each recurrent step, leaving cross-loop computational
redundancy untapped. To address these challenges, this paper proposes \textbf{LoopDAS},
a training-free activation sparsity method for looped language models.
By combining delta-guided cross-loop updates with rotations fitted to
cross-loop activation differences, LoopDAS substantially reduces
per-step computation while preserving model performance, providing an
efficient solution for accelerating inference in looped language
models. Our contributions are as follows:

\begin{itemize}
    \item We propose \textbf{Delta-Guided Cross-Loop Updates}, which
    select channels to update based on the difference between the
    current projection input and the cached effective input. Reusing
    the previous contributions of the remaining channels turns each
    full projection into a sparse incremental update to the cached
    output.

    \item We introduce \textbf{Cross-Loop Difference Calibration and
    Rotation}, which fits orthogonal rotations using cross-loop
    activation differences from dense calibration trajectories and
    projection weight statistics. This improves the approximation of
    the full projection increment under the same channel budget.

    \item We conduct a \textbf{cross-model evaluation} on Ouro-1.4B,
    Ouro-2.6B, and Huginn. Across multiple activation sparsity levels,
    LoopDAS achieves lower WikiText-2 and C4 perplexity than TEAL,
    WINA, and LaRoSA. LoopDAS also achieves the highest average
    accuracy on downstream tasks. In particular, at 60\% sparsity,
    LoopDAS achieves \textbf{62.77\%} average accuracy across eight
    zero-shot tasks on Huginn, close to the dense baseline of 62.80\%,
    demonstrating its ability to preserve model quality at high
    sparsity.

    \item We design \textbf{custom GPU kernels for decoding
    acceleration} tailored to LoopDAS. The kernels load only the
    weights for selected channels to compute each projection increment
    and accumulate it into the cached projection output. In end-to-end
    decoding experiments, LoopDAS achieves a
    \textbf{1.228--1.457\(\times\)} speedup over dense execution.
\end{itemize}

\section{Related Works}
\subsection{Looped Language Models}
\label{sec:related-looped-language-models}
Looped language models repeatedly apply a set of Transformer layers
with shared parameters to refine each token's hidden representation
along the depth dimension. The Universal Transformer
\citep{dehghani2019universal} was an early example of depth recurrence
in a self-attention architecture. Subsequent work extended this design
to large language models (LLMs), using the number of recurrent steps
to control test-time compute. Ouro \citep{zhu2025ouro} incorporates
latent reasoning into pretraining and uses an entropy-regularized
objective to learn how to allocate recurrent depth across inputs.
With this training scheme, Ouro-1.4B and Ouro-2.6B achieve performance
comparable to that of larger language models on several benchmarks,
illustrating the potential of recurrence to improve reasoning at
smaller parameter scales. Huginn \citep{geiping2025huginn} places a
recurrent Transformer block between input and output modules, allowing
a single model to perform additional latent reasoning by running more
recurrent steps. Dory~1.0 \citep{fishman2026dory} introduces recurrence
into a normalized Transformer (nGPT) with interleaved sliding-window
and full attention. Its post-training assigns more recurrent steps to
harder prompts, and deeper recurrence yields notable gains on code
generation, agentic, and long-context tasks. In these models, the
number of recurrent steps controls the amount of computation allocated
to each token while the parameter count stays fixed.

Although additional recurrent steps can improve performance on complex
tasks, they also increase the computational cost of generating each
token. Recent inference work examines how to preserve these quality
gains while controlling decoding latency and GPU memory usage.
Continuous Depth Batching \citep{schwethelm2026cdb} schedules execution
at the granularity of individual recurrent steps, so tokens that exit
the loop can be removed from subsequent recurrent batches. Loop Behind
\citep{gong2026loopbehind} distinguishes the contribution of extra
recurrent steps to the next-token prediction at the current position
from their contribution to the KV states used by later tokens. This
distinction allows some recurrent computation to be moved off the
current token's decoding critical path. \citet{lu2026loopserving} show
that recurrence amplifies the overhead of repeatedly executed small
kernels and use kernel fusion to improve throughput under light load.
Dory~1.0 \citep{fishman2026dory} limits memory usage by retaining only
the KV states from the final recurrent step. Looped Causal
Encoder-Decoders \citep{leng2026loopedced} share the KV cache across
steps in the recurrent encoder to keep cache size independent of
recurrent depth. These studies improve inference efficiency primarily
through recurrent-step scheduling, kernel execution, and KV cache
management. However, successive steps within the recurrent block
process the evolving representation of the same token. The potential
to exploit relationships between these representations to avoid
redundant computation and improve inference efficiency has received
relatively little attention.

\subsection{Activation Sparsity}
\label{sec:related-activation-sparsity}
Activation sparsity reduces inference costs by skipping computations
associated with activation channels that have little effect on the
output. Existing methods fall into two categories, training-based and
training-free, depending on whether introducing sparsity requires
additional training of the model or a selection module
\citep{chen2026wina}.

\noindent\textbf{Training-based methods.}
Training-based activation sparsity methods can be grouped into two
approaches. The first learns to select which computational units to
execute for a given input. Switch Transformer \citep{fedus2022switch}
activates a single expert per token in each sparse layer, allowing
model capacity to grow while keeping per-token expert computation
roughly constant. Deja Vu \citep{liu2023dejavu} operates at the finer
granularity of attention heads and MLP neurons. A predictor identifies
the units to execute before the corresponding computation, allowing
the remaining units to be skipped and reducing decoding latency.
SGA-Sparse \citep{yin2026sgasparse} trains the existing SwiGLU gate
projection as a top-$k$ router, achieving high per-token sparsity over
FFN channels without adding router parameters. The second approach
changes the activation distribution during training so that more
channels naturally output zero. ProSparse \citep{song2025prosparse}
replaces the activation function with ReLU and gradually increases
sparsity regularization during continued training. On LLaMA2-7B, it
achieves approximately 89\% FFN activation sparsity while maintaining
downstream performance close to that of the original model.
\citet{cetin2026sparser} combine ReLU with sparsity regularization and
develop a storage format and GPU kernels for unstructured activation
sparsity. Their implementation turns computation skipped on zero
activations into higher batched inference throughput on GPUs.

Training-based methods allow the model to adapt to sparse execution
during optimization, helping preserve task performance at high
sparsity. This adaptation incurs additional training costs before
deployment, particularly when the base model parameters must be
updated. Changing the activation function or training the existing
gate typically requires continued training, which increases training
data requirements, backpropagation costs, and GPU memory usage
\citep{song2025prosparse,yin2026sgasparse}. A change in the base model
or target sparsity configuration may require adapting the learned
routing policy or activation distribution again. These training
requirements raise the cost of applying activation sparsity to existing
pretrained models and constrain its adoption in practical inference
settings.

\noindent\textbf{Training-free methods.}
Training-free methods apply activation sparsity directly to existing
pretrained checkpoints, avoiding the cost of retraining a model or
router for each checkpoint. This reduces the compute and time required
to adapt different models and has drawn considerable interest because
it makes sparse inference accessible in settings with limited training
resources. For example, CATS \citep{lee2024cats} thresholds intermediate
activations in gated MLPs, enabling feed-forward sparsity in pretrained
SwiGLU models without fine-tuning. TEAL \citep{liu2025teal} extends
magnitude thresholding to the inputs of attention and MLP projections
and uses a block-wise greedy search to allocate sparsity across
projections and limit quality loss. WINA \citep{chen2026wina} combines
current activation magnitudes with the norms of the corresponding
weight columns. This allows small activations associated with large
weight-column norms to be retained, improving model quality at
matched sparsity. LaRoSA \citep{liu2025larosa} fits a layer-wise
orthogonal rotation to calibration activations and applies top-$k$
selection in the rotated coordinates, allowing the retained channels
to better approximate the original projection output. All of these
methods select channels from the current input to approximate the
full projection at that step. In looped language models, however,
the same token passes through a projection with shared weights at
successive recurrent steps. Even a channel with a large current
activation may change very little across steps, in which case
recomputing its contribution makes little difference to the
projection output. Existing channel selection rules leave this
cross-step information unused.

\subsection{Incremental Inference and Computation Reuse}
\label{sec:related-incremental-inference}

When inputs or intermediate states change only slightly between successive
computations, earlier results can serve as a starting point for the
current computation. Incremental inference exploits this property by
computing updates to cached results, thereby reducing redundant
computation. Delta Networks \citep{neil2017deltanetworks} were an early
application of this idea to recurrent neural networks. They propagate
an update only when the change in a neuron's activation exceeds a
threshold and reuse cached accumulated results, reducing the matrix
operations and weight accesses required for state updates at each time
step. In video inference, substantial changes between adjacent frames
are often confined to a subset of spatial regions. Skip-Convolutions
\citep{habibian2021skipconvolutions} applies convolution to inter-frame
residuals and uses gates to skip regions with little effect on
predictions, focusing computation on the locations that require
updates. DeltaCNN \citep{parger2022deltacnn} propagates sparse
differences throughout the convolutional network. Each layer
accumulates output changes in a cache and retains small differences
that have yet to be propagated so that they can trigger an update
once they accumulate sufficiently. Eventful Transformers
\citep{dutson2023eventful} extends computation reuse to vision
Transformers by selecting representations to update at the granularity
of spatial tokens, reducing redundant projection and attention
computations across adjacent frames. Iterative denoising in diffusion
models also enables computation reuse across steps. $\Delta$-DiT
\citep{chen2026deltadit} caches the feature offsets produced by
Transformer blocks and applies them to the current inputs at later
denoising steps, skipping some block computations while retaining
information from the current input. TaylorSeer
\citep{liu2025taylorseer} uses finite differences of past features to
estimate how they evolve and applies a Taylor expansion to forecast
intermediate features at later denoising steps. The forecast replaces
full feature computation at selected time steps.

Looped language models repeatedly apply shared Transformer layers to
refine the hidden state of the same token across recurrent steps.
Successive recurrent steps apply the same linear map. The current
projection can therefore reuse the previous step's cached output and
compute updates only for the channels with the largest deviations from
their cached values. This skips the multiply--accumulate operations
associated with the remaining channels. LoopDAS turns this cross-step
computation reuse into channel-wise activation sparsity, reducing
projection costs at each step while keeping the original recurrent
depth. The result is more efficient inference while retaining the task
performance gains of recurrence.

\section{Methods}
\label{sec:loopdas-method}

LoopDAS is a training-free activation sparsity method for looped language
models. For each linear projection sparsified within the recurrent block,
LoopDAS caches the input vector used by that projection in the previous
recurrent step for each token. This vector is called the \emph{effective
input}. At the current recurrent step, LoopDAS subtracts the cached
effective input from the current projection input channel by channel, then
selects a subset of channels according to their difference scores and the
target sparsity. The selected channels take their current activation values,
while the remaining channels retain their cached values. The updated effective
input is used for the current projection and cached for the next step.
Because only the selected input channels change, the projection output can
be updated by computing their contributions to the output increment. To
reduce the output error incurred by skipping channel updates, LoopDAS uses
cross-step activation differences from the dense model to fit orthogonal
rotations during calibration. The resulting coordinate system allows the
projection increment to be approximated using fewer coordinates and is used
for online difference updates during inference. LoopDAS applies this
procedure to the Q, K, V, and O attention projections and the Gate, Up, and
Down MLP projections in the recurrent block.

\subsection{Delta-Guided Cross-Loop Updates}
\label{sec:loopdas-updates}
\begin{figure}[t]
    \centering
    \includegraphics[width=\linewidth]{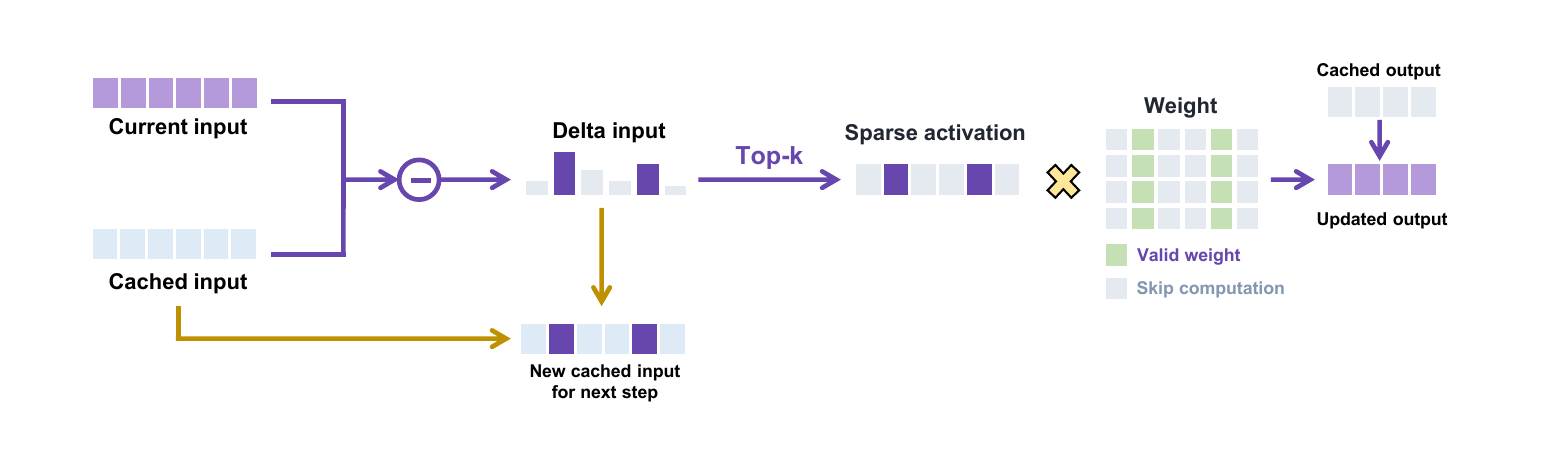}
    \caption{Delta-guided cross-loop updates in LoopDAS.}
    \label{fig:overview}
\end{figure}

Fig.~\ref{fig:overview} illustrates the update for a linear projection with input dimension $d$ in the recurrent block. For a given layer, projection, and token, let
$\mathbf{z}^{(r)} \in \mathbb{R}^{d}$ denote the current projection input
at recurrent step $r$, and let $\widehat{\mathbf{z}}^{(r-1)}$ denote the
effective input used at the previous step. At the start of each forward
pass, the effective input is initialized to
$\widehat{\mathbf{z}}^{(0)} = \mathbf{0}$. The input difference at step $r$
is
\begin{equation}
    \label{eq:loopdas-delta}
    \boldsymbol{\delta}^{(r)}
    = \mathbf{z}^{(r)} - \widehat{\mathbf{z}}^{(r-1)}.
\end{equation}

For a target sparsity $s$, LoopDAS selects
$k = \lfloor (1-s)d \rfloor$ channels to update per token. The score of
channel $j$ is $a_j^{(r)} = |\delta_j^{(r)}|\,\omega_j$. For the K and
Gate projections, $\omega_j$ is the $\ell_2$ norm of the $j$th column of
the corresponding projection matrix. For the other projections,
$\omega_j = 1$. Scores are computed in the coordinate system used by the
projection, using the corresponding weights. Let
$\mathcal{I}^{(r)} = \operatorname{TopK}(\mathbf{a}^{(r)}, k)$ be the
selected indices and $\mathbf{m}^{(r)}$ the corresponding binary mask.
The effective input is updated as
\begin{equation}
    \label{eq:loopdas-input-update}
    \widehat{\mathbf{z}}^{(r)}
    = \widehat{\mathbf{z}}^{(r-1)}
    + \mathbf{m}^{(r)} \odot \boldsymbol{\delta}^{(r)}.
\end{equation}

The selected channels take their current values, and the remaining channels
retain their cached values. The resulting $\widehat{\mathbf{z}}^{(r)}$ is
used both for the current projection and to compute the input difference
at the next step. Because the cache is initialized to zero, channels
omitted at the first step remain zero. A channel skipped for several steps
retains its value from the last update. Its score therefore reflects the
deviation from the value last written to the cache. This deviation can grow
enough to trigger an update even when the raw inputs change little between
successive steps.

Let $\widetilde{W}$ denote the projection matrix in the current coordinate
system and $\mathbf{b}$ the bias. Since the effective input is initialized
to $\widehat{\mathbf{z}}^{(0)}=\mathbf{0}$, the cached projection output
is initialized to $\mathbf{y}^{(0)}=\mathbf{b}$. The projection output
at recurrent step $r$ is then given by
\begin{equation}
    \label{eq:loopdas-output-update}
    \mathbf{y}^{(r)}
    = \widetilde{W}\widehat{\mathbf{z}}^{(r)} + \mathbf{b}
    = \mathbf{y}^{(r-1)}
      + \widetilde{W}_{:,\mathcal{I}^{(r)}}\,
        \boldsymbol{\delta}^{(r)}_{\mathcal{I}^{(r)}}.
\end{equation}

This identity gives a sparse implementation. The output from the previous
step can be cached, and the output increment can be computed using only the
selected weight columns.

\subsection{Cross-Loop Difference Calibration and Rotation}
\label{sec:loopdas-rotation}

Rotating the projection input changes how its cross-step differences
are distributed across coordinates, which affects the channels selected
by top-$k$ updates. To fit the rotation bases, LoopDAS runs the dense
model on calibration data and records the projection inputs at each
layer and recurrent step. For a group of projections that share a
rotation, let $\mathbf{h}_i^{(r)}$ denote the input for calibration
token $i$ at step $r$ before applying the channel-wise normalization
scales. Setting $\mathbf{h}_i^{(0)}=\mathbf{0}$ includes the first-step
input in the difference statistics. The cross-step differences and
their uncentered second moment are given by
\begin{equation}
    \label{eq:loopdas-calibration-moment}
    \begin{aligned}
        \mathbf{d}_i^{(r)}
        &= \mathbf{h}_i^{(r)} - \mathbf{h}_i^{(r-1)}, \\
        C &= \frac{1}{N}\sum_{i,r}
             \mathbf{d}_i^{(r)}
             \bigl(\mathbf{d}_i^{(r)}\bigr)^\top,
    \end{aligned}
\end{equation}
where $N$ is the total number of calibration token--step pairs, including
those at the first recurrent step. Let
$\Gamma$ be the diagonal matrix of channel-wise normalization scales, so
that the linear part of the original projection is
$W \Gamma \mathbf{h}_i^{(r)}$. The K and Gate projections serve as the
references for the Q/K/V and Gate/Up groups, respectively. Let
$\overline{W}_{\mathrm{a}} = W_{\mathrm{a}} \Gamma$ denote the reference
weights with the normalization scales folded in, and let
$G = \overline{W}_{\mathrm{a}}^{\top} \overline{W}_{\mathrm{a}}$ be
their Gram matrix over the input channels. The two matrices are normalized
by their respective traces and added with equal weight before
eigendecomposition:
\begin{equation}
    \label{eq:loopdas-rotation-basis}
    \begin{aligned}
        A &= \frac{C}{\max\{\operatorname{tr}(C), \epsilon\}}
           + \frac{G}{\max\{\operatorname{tr}(G), \epsilon\}}, \\
        A &= Q \Lambda Q^\top,
    \end{aligned}
\end{equation}
where $\epsilon = 10^{-12}$ and the columns of $Q$ are orthonormal
eigenvectors of $A$. Each basis is fitted once. During both calibration
and inference, each token embedding is mean-centered across its feature
dimension. Calibration uses input differences between adjacent recurrent
steps on dense trajectories. During inference, the difference is computed
as in Section~\ref{sec:loopdas-updates} by subtracting the cached effective
input from the current input.

During inference, the projection input is expressed as
$\mathbf{z} = Q^\top \mathbf{h}$, and each projection in the group uses
its pretransformed weight matrix $\widetilde{W} = (W \Gamma)Q$.
In exact arithmetic, the coordinate change preserves the linear map since
\begin{equation}
    \label{eq:loopdas-rotation-equivalence}
    \widetilde{W}\mathbf{z}
    = (W \Gamma)Q Q^\top \mathbf{h}
    = W \Gamma \mathbf{h}.
\end{equation}

Two bases are fitted independently for each shared layer. The Q, K, and V
projections share one basis, and the Gate and Up projections share the
other. Each fitted basis is reused across the recurrent steps of that
layer. The O and Down projections perform difference updates in their
original coordinates. For rotated projections, caching and top-$k$ updates
operate in the same rotated coordinates. The weight transformation can be
computed offline, while the input-side transformation $Q^\top$ is applied
during inference.


\section{Experiments}
\subsection{Experimental Setup}
\paragraph{Models.}
To evaluate the performance of LoopDAS across model scales and architectures, the experiments
compare Ouro-1.4B and Ouro-2.6B~\citep{zhu2025ouro} within the Ouro family and include Huginn~\citep{geiping2025huginn} 
for cross-family evaluation. 
\paragraph{Evaluation.}Language modeling performance
is measured by perplexity (PPL) on WikiText-2~\citep{merity2017wikitext} and C4~\citep{raffel2020c4} at sparsity levels of 40\%, 50\%, and 60\%. The downstream evaluation covers eight
zero-shot tasks (PIQA~\citep{bisk2020piqa}, WinoGrande~\citep{sakaguchi2020winogrande}, HellaSwag~\citep{zellers2019hellaswag}, BoolQ~\citep{clark2019boolq}, ARC-Easy, ARC-Challenge~\citep{clark2018arc}, OpenBookQA~\citep{mihaylov2018openbookqa}, and SciQ~\citep{welbl2017sciq}).
For each model, all methods use the same evaluation examples and protocols. Hardware efficiency is evaluated on Huginn by measuring end-to-end decoding latency and reporting speedup relative to the dense model. All experiments are conducted on NVIDIA A100 80GB PCIe GPUs.

\paragraph{Baselines.}LoopDAS is compared with the original dense models and three training-free
activation sparsity methods for large language models: TEAL~\citep{liu2025teal}, WINA~\citep{chen2026wina}, and
LaRoSA~\citep{liu2025larosa}. Originally designed for non-looped architectures, these methods
are adapted to apply their sparsification rules to the shared projections
at every recurrent step. To reproduce each baseline as faithfully as
possible, the adaptation preserves its channel selection rule and retains
the sparsity allocation strategy used in its implementation. At the same
overall sparsity target, allocating sparsity according to the sensitivity
of individual projections can better preserve model quality than uniform
allocation. LoopDAS assigns the same sparsity level to every layer.

\subsection{Language Modeling}
\label{sec:language-modeling}

For each model, LoopDAS fits the rotation matrices once using 32 sequences of 512 tokens selected at evenly spaced positions from the WikiText-2 training split. The same rotation matrices are used at all three sparsity levels. Each baseline follows its own calibration procedure. Evaluation on WikiText-2 uses the full raw test split, while evaluation on C4 uses a fixed subset of the English validation split. For a given model, all methods are evaluated on the same samples. 

Table~\ref{tab:language-modeling-ppl} reports perplexity on WikiText-2
and C4 for the dense models and for each sparsification method at
40\%, 50\%, and 60\% sparsity.

\begin{table*}[t]
    \centering
    \caption{Perplexity on WikiText-2 and the C4 validation subset.
    Each cell reports WikiText-2 / C4 PPL. Bold marks the lowest PPL
    among sparse methods for each dataset, model, and sparsity.}
    \label{tab:language-modeling-ppl}
    \small
    \setlength{\tabcolsep}{5pt}
    \renewcommand{\arraystretch}{1.12}
    \begin{tabular}{lclccc}
        \toprule
        \multirow{2}{*}{Model}
        & \multirow{2}{*}{Dense PPL\,\(\downarrow\)}
        & \multirow{2}{*}{Method}
        & \multicolumn{3}{c}{PPL under activation sparsity\,\(\downarrow\)} \\
        \cmidrule(lr){4-6}
        & & & 40\% & 50\% & 60\% \\
        \midrule

        \multirow{4}{*}{Ouro-1.4B}
        & \multirow{4}{*}{8.602\,/\,12.607}
        & TEAL
        & 9.302\,/\,13.470 & 10.587\,/\,15.134 & 15.255\,/\,22.119 \\
        & & WINA
        & 9.202\,/\,13.285 & 10.321\,/\,14.613 & 14.631\,/\,20.462 \\
        & & LaRoSA
        & 9.230\,/\,13.463 & 10.109\,/\,14.864 & 12.550\,/\,18.523 \\
        & & \loopdascell{LoopDAS}
          & \loopdascell{\textbf{8.865\,/\,12.892}}
          & \loopdascell{\textbf{9.337\,/\,13.433}}
          & \loopdascell{\textbf{10.826\,/\,15.291}} \\
        \midrule

        \multirow{4}{*}{Ouro-2.6B}
        & \multirow{4}{*}{7.613\,/\,11.422}
        & TEAL
        & 8.080\,/\,11.993 & 8.914\,/\,13.054 & 11.803\,/\,16.842 \\
        & & WINA
        & 7.996\,/\,11.957 & 8.801\,/\,12.914 & 11.287\,/\,15.843 \\
        & & LaRoSA
        & 8.001\,/\,11.978 & 8.619\,/\,12.929 & 10.330\,/\,15.611 \\
        & & \loopdascell{LoopDAS}
          & \loopdascell{\textbf{7.749\,/\,11.594}}
          & \loopdascell{\textbf{8.017\,/\,11.927}}
          & \loopdascell{\textbf{8.944\,/\,13.117}} \\
        \midrule

        \multirow{4}{*}{Huginn}
        & \multirow{4}{*}{9.364\,/\,12.890}
        & TEAL
        & 9.794\,/\,13.444 & 10.840\,/\,14.842 & 14.101\,/\,19.512 \\
        & & WINA
        & 9.508\,/\,13.069 & 9.747\,/\,13.366 & 10.330\,/\,14.080 \\
        & & LaRoSA
        & 9.534\,/\,13.283 & 9.769\,/\,13.914 & 10.405\,/\,15.803 \\
        & & \loopdascell{LoopDAS}
          & \loopdascell{\textbf{9.364\,/\,12.889}}
          & \loopdascell{\textbf{9.362\,/\,12.887}}
          & \loopdascell{\textbf{9.361\,/\,12.887}} \\
        \bottomrule
    \end{tabular}
\end{table*}

As shown in Table~\ref{tab:language-modeling-ppl}, LoopDAS achieves the
lowest perplexity (PPL) among the sparse methods on both datasets at all
three sparsity levels. As the sparsity increases from 40\% to
60\%, the PPL gap between LoopDAS and the strongest sparse baseline at
each sparsity level consistently widens on both datasets. For Ouro-2.6B
at 40\% sparsity, LoopDAS achieves approximately 3\% lower PPL than WINA,
the strongest baseline at that sparsity level, on both WikiText-2 and C4.
At 60\% sparsity, LoopDAS achieves PPLs of 8.944 and 13.117, respectively,
which are 13.4\% and 16.0\% lower than those of LaRoSA, the strongest
baseline at that level. On Huginn, LoopDAS maintains near-dense perplexity
on both datasets even at 60\% sparsity.

\subsection{Downstream Evaluation}
\label{sec:downstream-evaluation}

To assess how well LoopDAS preserves downstream performance at different
levels of activation sparsity, the evaluation covers zero-shot
multiple-choice tasks, knowledge across academic disciplines,
mathematical reasoning, and code generation. For the eight zero-shot
tasks, candidate answers are scored by their conditional log-likelihood.
BoolQ and WinoGrande use the raw scores, while the other six tasks use
length-normalized scores. Average accuracy is computed as the arithmetic
mean of the eight task accuracies. Table~\ref{tab:huginn-zero-shot} presents the
zero-shot results for Huginn at three sparsity levels.

\begin{table*}[t]
    \centering
    \caption{Zero-shot accuracy of Huginn on eight benchmarks.
    All scores are percentages. Average is the unweighted mean across
    the eight benchmarks. Bold marks the highest score in each column
    among sparse methods at the same sparsity level.}
    \label{tab:huginn-zero-shot}
    \small
    \setlength{\tabcolsep}{4pt}
    \renewcommand{\arraystretch}{1.12}
    \begin{tabular}{ll*{9}{c}}
        \toprule
        Sparsity & Method & PIQA & WinoGrande & HellaSwag & BoolQ
        & ARC-E & ARC-C & OBQA & SciQ & Average\,\(\uparrow\) \\
        \midrule

        0\% & Dense & 75.68 & 61.01 & 66.76 & 66.54
            & 64.23 & 37.80 & 40.00 & 90.40 & 62.80 \\
        \midrule

        \multirow{4}{*}{40\%}
        & TEAL   & 74.70 & 60.06 & 63.44 & 63.43
                 & 63.05 & 36.26 & 39.40 & 89.40 & 61.22 \\
        & WINA   & 75.41 & 60.69 & 65.91 & \textbf{66.67}
                 & 64.31 & 37.12 & 40.00 & 89.90 & 62.50 \\
        & LaRoSA & 75.24 & 60.30 & 64.13 & 62.72
                 & 63.30 & 36.60 & \textbf{40.80} & 88.70 & 61.48 \\
        & \loopdascell{LoopDAS}
        & \loopdascell{\textbf{75.73}} & \loopdascell{\textbf{61.01}}
        & \loopdascell{\textbf{66.61}} & \loopdascell{66.54}
        & \loopdascell{\textbf{64.44}} & \loopdascell{\textbf{37.97}}
        & \loopdascell{40.40} & \loopdascell{\textbf{90.30}}
        & \loopdascell{\textbf{62.88}} \\
        \midrule

        \multirow{4}{*}{50\%}
        & TEAL   & 72.20 & 58.09 & 59.53 & 57.52
                 & 58.71 & 33.87 & 36.60 & 87.60 & 58.02 \\
        & WINA   & 75.63 & \textbf{62.19} & 64.76 & \textbf{66.48}
                 & 63.64 & 35.84 & 39.60 & 89.90 & 62.25 \\
        & LaRoSA & 73.83 & 61.25 & 61.83 & 57.22
                 & 62.25 & 36.26 & 38.40 & 88.00 & 59.88 \\
        & \loopdascell{LoopDAS}
        & \loopdascell{\textbf{75.68}} & \loopdascell{60.22}
        & \loopdascell{\textbf{66.76}} & \loopdascell{66.24}
        & \loopdascell{\textbf{64.44}} & \loopdascell{\textbf{38.05}}
        & \loopdascell{\textbf{40.20}} & \loopdascell{\textbf{90.30}}
        & \loopdascell{\textbf{62.74}} \\
        \midrule

        \multirow{4}{*}{60\%}
        & TEAL   & 68.55 & 55.33 & 50.21 & 48.72
                 & 50.38 & 29.86 & 31.60 & 81.60 & 52.03 \\
        & WINA   & 75.19 & 59.91 & 62.95 & \textbf{66.30}
                 & 62.92 & 36.26 & 38.60 & 89.50 & 61.45 \\
        & LaRoSA & 71.44 & 57.30 & 56.69 & 44.98
                 & 56.73 & 31.66 & 35.00 & 82.80 & 54.58 \\
        & \loopdascell{LoopDAS}
        & \loopdascell{\textbf{75.73}} & \loopdascell{\textbf{60.46}}
        & \loopdascell{\textbf{66.58}} & \loopdascell{\textbf{66.30}}
        & \loopdascell{\textbf{64.48}} & \loopdascell{\textbf{37.71}}
        & \loopdascell{\textbf{40.60}} & \loopdascell{\textbf{90.30}}
        & \loopdascell{\textbf{62.77}} \\
        \bottomrule
    \end{tabular}
\end{table*}
As shown in Table~\ref{tab:huginn-zero-shot}, LoopDAS achieves the highest
average accuracy among the sparse methods at all three sparsity levels.
At 40\% sparsity, LoopDAS reaches 62.88\%, exceeding WINA, the strongest
sparse baseline at this level, by 0.38 percentage points and slightly
surpassing the dense model's accuracy of 62.80\%. At 50\% sparsity,
LoopDAS achieves 62.74\%, a lead of 0.49 percentage points over WINA.
At 60\% sparsity, the gaps between the baselines and the dense model
widen. TEAL, LaRoSA, and WINA fall 10.77, 8.22, and 1.35 percentage
points below the dense model, respectively. LoopDAS maintains an average
accuracy of 62.77\%, just 0.03 percentage points below the dense model
and 1.32 percentage points above WINA. The lead over the strongest
sparse baseline thus increases as sparsity rises from 40\% to 60\%.

At 60\% sparsity, LoopDAS outperforms WINA on seven of the eight tasks
and matches its accuracy on BoolQ. The gains on HellaSwag, OpenBookQA,
and ARC-Easy are 3.63, 1.80, and 1.56 percentage points, respectively.
LoopDAS also stays within 0.55 percentage points of the dense model
on every task, showing that Huginn's near-dense average accuracy is
accompanied by consistent performance across individual tasks.





\subsection{Hardware Efficiency}
To evaluate the decoding efficiency of LoopDAS, per-token decoding
latency was measured on Huginn at different activation sparsity levels
with a batch size of one. Both the dense baseline and the sparse
configurations used a static KV cache and CUDA Graphs. Each run began
with a dense prefill of 512 input tokens, followed by token-by-token
decoding of a fixed 32-token continuation. Timing began after prefill
and covered only the decoding phase. Two WikiText-2 samples were used,
with four runs per sample. The median latency was computed for each
sample, and the two medians were averaged and reported in milliseconds
per token (ms/token). Speedup was computed by dividing the dense
baseline's decoding latency by that of the corresponding sparse
configuration.
\begin{table}[t]
    \centering
    \caption{Decoding latency, speedup, and WikiText-2 perplexity for Huginn at different activation sparsity levels. Latency is measured after prefill, and speedup is reported relative to dense decoding.}
    \label{tab:huginn-decoding-speed}
    \small
    \setlength{\tabcolsep}{7pt}
    \renewcommand{\arraystretch}{1.12}
    \begin{tabular}{cccc}
        \toprule
        Sparsity
        & \begin{tabular}[c]{@{}c@{}}
              Latency\,\(\downarrow\) \\
              (ms/token)
          \end{tabular}
        & Speedup\,\(\uparrow\)
        & PPL\,\(\downarrow\) \\
        \midrule
        Dense & 90.63 & \(1.000\times\) & 9.3644 \\
        \midrule
        40\%  & 73.78 & \(1.228\times\) & 9.3640 \\
        50\%  & 69.69 & \(1.300\times\) & 9.3617 \\
        60\%  & 66.12 & \(1.371\times\) & 9.3606 \\
        70\%  & 64.20 & \(1.412\times\) & 9.3576 \\
        80\%  & 62.21 & \(1.457\times\) & 9.3779 \\
        90\%  & 60.93 & \(1.487\times\) & 9.8949 \\
        \bottomrule
    \end{tabular}
\end{table}

As shown in Table~\ref{tab:huginn-decoding-speed}, decoding latency
decreased as activation sparsity increased. At 40\% sparsity, LoopDAS
reduced latency from 90.63 to 73.78~ms/token, yielding a
\(1.228\times\) speedup. At 80\% sparsity, latency fell to
62.21~ms/token, a \textbf{31.4\%} reduction relative to the dense
baseline and a \(\mathbf{1.457\times}\) speedup. WikiText-2 perplexity
remained close to the dense baseline, increasing only slightly from
9.3644 to 9.3779.

\subsection{Ablation Studies}

To assess the contribution of each component to LoopDAS, Delta-Guided
Cross-Loop Updates (DCU) and Cross-Loop Difference Calibration and
Rotation (CDCR) were ablated separately on Ouro-2.6B. Perplexity (PPL)
was measured on WikiText-2 at target activation sparsities of 40\%,
50\%, and 60\%. All configurations sparsified the same projections
under the same sparsity budgets. When DCU was removed, the rotation
fitted by CDCR in the full LoopDAS configuration was retained. Channels
were selected independently at each recurrent step based on the current
activations, and unselected channels were set to zero. When CDCR was
removed, DCU was retained and delta updates were performed in the original
channel coordinates. Table~\ref{tab:ablation-ouro26} reports the PPL of
each configuration and its relative increase over full LoopDAS at the
same sparsity level.

\begin{table}[t]
    \centering
    \caption{Ablation results on WikiText-2 for Ouro-2.6B.
    Values in parentheses indicate the relative increase in PPL
    over LoopDAS at the same target sparsity.
    Bold marks the lowest PPL in each column.}
    \label{tab:ablation-ouro26}
    \footnotesize
    \setlength{\tabcolsep}{4pt}
    \renewcommand{\arraystretch}{1.12}
    \begin{tabular}{lccc}
        \toprule
        & \multicolumn{3}{c}{PPL under activation sparsity\,\(\downarrow\)} \\
        \cmidrule(lr){2-4}
        Configuration & 40\% & 50\% & 60\% \\
        \midrule
        LoopDAS  & \textbf{7.749} & \textbf{8.017} & \textbf{8.944} \\
        w/o DCU  & 8.249 (+6.45\%) & 9.165 (+14.32\%) & 11.601 (+29.70\%) \\
        w/o CDCR & 7.809 (+0.76\%) & 8.231 (+2.68\%)  & 10.067 (+12.55\%) \\
        \bottomrule
    \end{tabular}
\end{table}

As shown in Table~\ref{tab:ablation-ouro26}, full LoopDAS achieved the
lowest PPL at all three sparsity levels. Removing DCU increased PPL by
\textbf{6.45\%} at 40\% sparsity and by \textbf{29.70\%} at 60\% sparsity.
At 60\% sparsity, computing each sparse projection independently yielded
a PPL of \textbf{11.601}, compared with \textbf{8.944} for full LoopDAS
with cross-loop delta updates. This suggests that reusing previous
projection contributions helps preserve language modeling quality as
higher sparsity leaves fewer channels available for updates at each
step. The benefit of CDCR also increased with sparsity. At 60\% sparsity,
removing CDCR increased PPL from \textbf{8.944} to \textbf{10.067},
a relative increase of \textbf{12.55\%}. This result shows that fitting
the rotation to cross-loop differences further reduces the quality loss
from sparsification.

To assess whether LoopDAS retains its quality advantage under
low-precision weights, C4 perplexity (PPL) was measured on Huginn with
FP16, INT8, and INT4 weights. LoopDAS and WINA, the strongest sparse
baseline on Huginn, were evaluated at target activation sparsities of
40\%, 50\%, and 60\%. A dense baseline with 0\% activation sparsity was
included at each weight precision. FP16 served as the reference
precision. For INT8 and INT4, GPTQ~\citep{frantar2023gptq} was applied
to the weights of the linear projections in the shared recurrent block,
with a group size of 128. LoopDAS and WINA were quantized in their
respective rotated coordinate systems, while the dense baseline was
quantized in the original coordinates. All GPTQ configurations used the
same 32 sequences of 512 tokens from the WikiText-2 training split for
calibration. All PPL results were measured on the same C4 validation
subset.
\begin{table}[t]
    \centering
    \caption{Huginn perplexity on the C4 validation subset under activation
    sparsity and weight-only quantization. INT8 and INT4 use GPTQ on the
    shared recurrent-block projections. Bold marks the lower PPL among
    sparse methods at each sparsity and weight precision.}
    \label{tab:huginn-quantization}
    \small
    \setlength{\tabcolsep}{5pt}
    \renewcommand{\arraystretch}{1.12}
    \begin{tabular}{clccc}
        \toprule
        Sparsity & Method
        & \(\mathrm{FP}_{16}\)
        & \(\mathrm{INT}_{8}\)
        & \(\mathrm{INT}_{4}\) \\
        \midrule
        0\% & Dense & 12.888 & 12.889 & 13.172 \\
        \midrule
        \multirow{2}{*}{40\%}
        & WINA & 13.064 & 13.068 & 13.843 \\
        & \cellcolor{loopdaslavender}LoopDAS
        & \cellcolor{loopdaslavender}\textbf{12.886}
        & \cellcolor{loopdaslavender}\textbf{12.888}
        & \cellcolor{loopdaslavender}\textbf{13.490} \\
        \midrule
        \multirow{2}{*}{50\%}
        & WINA & 13.367 & 13.369 & 14.198 \\
        & \cellcolor{loopdaslavender}LoopDAS
        & \cellcolor{loopdaslavender}\textbf{12.885}
        & \cellcolor{loopdaslavender}\textbf{12.886}
        & \cellcolor{loopdaslavender}\textbf{13.489} \\
        \midrule
        \multirow{2}{*}{60\%}
        & WINA & 14.071 & 14.081 & 15.059 \\
        & \cellcolor{loopdaslavender}LoopDAS
        & \cellcolor{loopdaslavender}\textbf{12.885}
        & \cellcolor{loopdaslavender}\textbf{12.887}
        & \cellcolor{loopdaslavender}\textbf{13.489} \\
        \bottomrule
    \end{tabular}
\end{table}

As shown in Table~\ref{tab:huginn-quantization}, LoopDAS achieved lower
PPL than WINA at every tested weight precision and activation sparsity.
With INT8 weights, the PPL of LoopDAS remained close to that of the INT8
dense baseline at all three sparsity levels. INT4 quantization increased
the dense model's PPL from 12.888 to 13.172. At 60\% activation sparsity with INT4 weights, LoopDAS achieved a PPL of \textbf{13.489}, which was \textbf{2.4\%} higher than that of the INT4 dense baseline and \textbf{10.4\%} lower than that of WINA. These results show that LoopDAS can be combined with low-bit weight quantization while limiting the additional increase in PPL from
high activation sparsity.

\section{Conclusion}

In this paper, we propose LoopDAS, a training-free activation sparsity method for looped language models. LoopDAS uses delta-guided cross-loop updates to select channels based on the difference between the current projection input and the cached effective input. It computes output increments only for the selected channels, which enables efficient activation sparsity in shared projections. To improve the accuracy of these updates, LoopDAS introduces cross-loop difference calibration and rotation. It fits orthogonal bases using activation differences from dense calibration trajectories and projection weight statistics, which improves the approximation of the full projection increment under the same channel budget. On Ouro-1.4B, Ouro-2.6B, and Huginn, LoopDAS achieves lower perplexity than existing baselines on WikiText-2 and C4 at activation sparsity levels of 40\%, 50\%, and 60\%. On Huginn at 60\% sparsity, LoopDAS achieves an average accuracy of 62.77\% across eight zero-shot tasks, close to the dense model's 62.80\% and 1.32 percentage points above the strongest sparse baseline. In end-to-end decoding evaluations on an NVIDIA A100 GPU, the custom kernels deliver a 1.228--1.457\(\times\) speedup. LoopDAS therefore offers an efficient solution for accelerating inference in looped language models through activation sparsity.

\bibliographystyle{unsrtnat}
\bibliography{references}  






\end{document}